\PassOptionsToPackage{table}{xcolor}
\documentclass[11pt]{article}
\usepackage[preprint]{acl}
\usepackage{microtype}
\usepackage{iftex}
\usepackage{graphicx}
\usepackage{enumitem}
\usepackage[T1]{fontenc}
\usepackage[utf8]{inputenc}
\usepackage{times}
\usepackage{latexsym}
\newcommand{\textbengali}[1]{\textit{[Bangla]}}
\usepackage{graphicx}
\usepackage{booktabs}
\usepackage{float}
\usepackage{multirow}
\usepackage{xcolor}
\definecolor{cqblue}{HTML}{2D5C86}
\definecolor{cqnavy}{HTML}{16324F}
\definecolor{cqgreen}{HTML}{1F7A50}
\definecolor{cqpurple}{HTML}{5A3FA6}
\definecolor{cqred}{HTML}{B8361F}
\definecolor{cqgold}{HTML}{E0B100}
\definecolor{cqgray}{HTML}{7D8984}
\colorlet{seccol}{cqblue}
\colorlet{hdr}{cqblue!16}
\colorlet{hl}{cqgold!24}
\colorlet{cq}{cqblue}
\usepackage{enumitem}
\usepackage{tikz}
\usetikzlibrary{positioning,arrows.meta,fit,backgrounds}
\usepackage{hyperref}
\newcommand{\iconGlobe}{\tikz[baseline=-0.6ex,line width=0.55pt,x=1ex,y=1ex]{\draw (0,0) circle (0.78);\draw (0,0) ellipse (0.33 and 0.78);\draw (-0.78,0)--(0.78,0);\draw (-0.66,0.4)--(0.66,0.4);\draw (-0.66,-0.4)--(0.66,-0.4);}}
\newcommand{\iconHF}{\raisebox{-0.35ex}{\includegraphics[height=2.2ex]{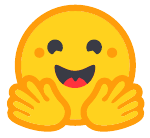}}}
\newcommand{\iconVideo}{\raisebox{-0.1ex}{\includegraphics[height=1.55ex]{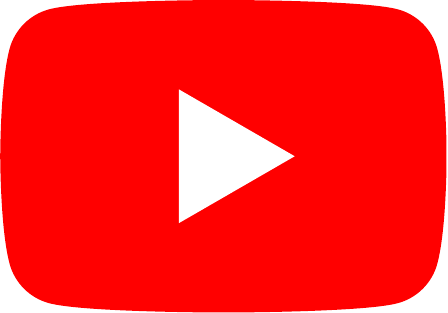}}}

\usepackage{tcolorbox}
\tcbuselibrary{skins,breakable}
\usepackage{titlesec}
\usepackage{needspace}
\hypersetup{citecolor=cqgreen, linkcolor=cqblue, urlcolor=cqpurple}
\arrayrulecolor{cqblue!70!black}
\titleformat{\section}{\needspace{6\baselineskip}\large\bfseries\color{cqnavy}\raggedright}
  {\tikz[baseline=(n.base)]\node[fill=seccol,text=white,rounded corners=2pt,inner sep=2.6pt,minimum width=1.45em](n){\thesection};}
  {0.5em}{}[\vspace{-2pt}{\color{seccol!55}\titlerule[0.7pt]}]
\titleformat{name=\section,numberless}{\needspace{6\baselineskip}\large\bfseries\color{cqnavy}\raggedright}
  {}{0em}{}[\vspace{-2pt}{\color{seccol!55}\titlerule[0.7pt]}]
\titleformat{\subsection}{\normalsize\bfseries\color{seccol}\raggedright}{\thesubsection}{0.5em}{}
\titlespacing*{\section}{0pt}{2.2ex plus 0.5ex minus 0.2ex}{1.2ex plus 0.3ex}
\titlespacing*{\subsection}{0pt}{1.8ex plus 0.5ex minus 0.2ex}{0.8ex plus 0.2ex}

\newcommand{\parhead}[1]{{\color{seccol}\rule[0.05ex]{0.55em}{0.55em}}\,{\color{cqnavy}\textbf{#1}}}

\tcbset{cqbase/.style={enhanced, breakable, boxrule=0.6pt, arc=2mm,
  left=5pt, right=5pt, top=4pt, bottom=4pt, before skip=6pt, after skip=6pt,
  fonttitle=\bfseries, coltitle=white, toptitle=1pt, bottomtitle=1pt}}
\newtcolorbox{summarybox}{
  colback=cqblue!5,
  colframe=cqblue!55,
  boxrule=0.5pt,
  arc=1.5mm,
  left=5pt,
  right=5pt,
  top=3pt,
  bottom=3pt,
  before skip=8pt,
  after skip=4pt,
  breakable=false,
  parbox=false
}

\NewDocumentCommand{\insummary}{O{} m}{%
  \Needspace{4\baselineskip}%
  \begin{summarybox}
    \if\relax\detokenize{#1}\relax
    \else
      \textbf{#1}.
    \fi
    #2
  \end{summarybox}%
}

\makeatletter
\renewenvironment{abstract}{%
  \begin{tcolorbox}[cqbase, colback=cqblue!5, colframe=cqblue, title={\large Abstract},
    colbacktitle=cqblue, attach boxed title to top center={yshift=-2.2mm},
    boxed title style={arc=1.5mm, boxrule=0pt}, top=7pt]
  \fontsize{10}{12}\selectfont}{\end{tcolorbox}}
\AtBeginDocument{%
\def\@maketitle{\vbox{\hsize\textwidth\linewidth\hsize\centering
  {\Large\bfseries\color{cqnavy}\@title\par}\vskip 10pt
  {\large\begin{tabular}[t]{c}\bfseries\@author\end{tabular}\par}
  \vskip 14pt}}}
\makeatother
\newcommand{\linkpill}[3]{\tcbox[on line, enhanced, boxrule=0.6pt, arc=2.6mm, colback=#1!8, colframe=#1,
  left=4pt, right=4pt, top=1.5pt, bottom=1.5pt]{\href{#2}{\color{#1!75!black}#3}}}

\AddToHook{shipout/background}{\put(0,-4){\tikz{\shade[left color=cqblue, middle color=cqgreen, right color=cqpurple] (0,0) rectangle (\paperwidth,4pt);}}}

\newcommand{\PH}[1]{\textcolor{red}{\textbf{[#1]}}}
\newcommand{\sys}{\textsc{CharterQA}}
\newcommand{\data}{\textsc{CharterBase}}
\newcommand{\fw}{\textsc{RouteFill}}

\title{CharterQA: Answering Everyday Citizen Questions from\\
Source-Linked Government Service Records}

\def\videourl{https://youtu.be/9nUJ5yC3CZE}
\author{AHM Fuad$^{1,2*}$\quad Risalat Labib$^{1,2*}$\quad Tahmid Razit$^{3}$\quad Iffat Bin Hossain$^{2}$ \\
  \bfseries Shubhashis Roy Dipta$^{4}$\quad Azmine Toushik Wasi$^{5,6}$ \\[1pt]
  \small
  $^{1}$Factorite
  $^{2}$Bangladesh University of Engineering \& Technology
  $^{3}$Ahsanullah University of Science \&  Technology
  \\[-3pt]
  \small $^{4}$University of Maryland, Baltimore County $^{5}$University of Surrey
  $^{6}$Computational Intelligence and Operations Laboratory
  \\[1pt]
  \small\texttt{\{ahmfuad9, risalatlabib, tahmidrazit, iffatbinhossain\}@gmail.com,}\\[-4pt]
  \small\texttt{sroydip1@umbc.edu, a.wasi@surrey.ac.uk} \\[4pt]
  \normalfont\normalsize
  \linkpill{cqblue}{https://charterqa.factorite.com}{\iconGlobe\ Live Demo}\quad
  \linkpill{cqgold}{https://huggingface.co/datasets/ahmfuad01/CharterBase}{\iconHF\ Data}\quad
  \linkpill{cqgreen}{https://github.com/ahmfuad/CharterQA}{\texttt{</>}\ Code}\quad
  \ifx\videourl\empty\iconVideo\ \PH{Demo Video}\else\linkpill{cqred}{\videourl}{\iconVideo\ Demo Video}\fi}

\begin{document}
\maketitle
{\renewcommand{\thefootnote}{*}\footnotetext{Equal contribution.}}

\begin{abstract}
Citizens need accurate facts about government services, including fees, required documents and processing times. Governments publish these in \textit{citizen charters}, which offices maintain separately and update over time. Yet citizens ask in everyday language, and general chatbots often return incorrect facts. We present \sys{}, a deployed chatbot built on \fw{}, which answers from source linked charter records. It matches questions to records, clarifies ambiguous services and fills answers directly from cited cells. Staff can upload new charters and approve field level changes. We also release \data{}, comprising 38,742 records from 1,186 Bangladeshi charters with human reviewed test questions. On 50 volunteer written questions, the GPU free deployed system achieves 70\% accuracy, versus at most 30\% for RAG. On generated questions, it achieves 96.6\% accuracy when the service is specified and 68.7\% otherwise, outperforming four RAG baselines. In a survey of 56 citizens, 82\% preferred using this tool again, compared with 14\% for ChatGPT and 21\% for Google, indicating strong preference for source grounded answers provided in \sys{}.
\end{abstract}

\vspace{5mm}
\section{Introduction}
\label{sec:intro}

\begin{figure*}[t]
\centering
\includegraphics[width=\textwidth]{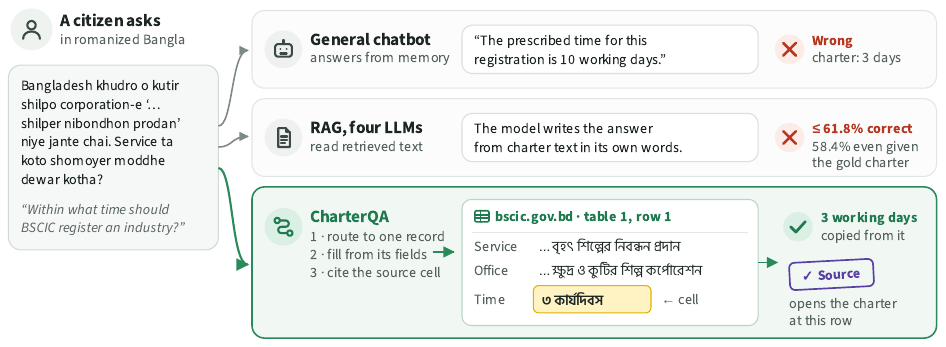}
\caption{\textbf{A test question in romanized Bangla.} A general chatbot (GPT-6
Luna, closed-book) states a wrong time; retrieval-augmented generation is
limited by how the model reads charter text. \sys{} routes the
question to one service record, copies the answer from its cell, and links it
to the source row.}
\label{fig:teaser}
\end{figure*}

Before visiting a government office, citizens need exact facts about fees, required documents, processing times and responsible officers. Governments publish service standards in \emph{citizen charters}~\cite{ukcharter1991,drewry2005charters}. In Bangladesh, our focus, government offices are required to publish a charter~\cite{ferdous2021cc,cabinet2017charter}: a table of each service's fee, required documents, time limit and responsible officer~\cite{cabinet2017charter}. However, services vary across offices, and charters are scattered across more than a thousand websites, often in PDFs with outdated font encodings. The national portal~\cite{nationalportal}, myGov~\cite{mygov} and the 333 helpline~\cite{helpline333} provide service access. Our focus is different: answering free-form questions from office-level charter records, with the source of each fact.

The need is substantial. Bangladesh has 169.8 million people~\cite{bbs2023census}. A national survey of 15,515 households found that 70.9\% of households using public or private services encountered corruption, including bribes (50.8\%), delays (44.8\%) and harassment or misbehavior (27.3\%)~\cite{tib2024nhs}. Among those who paid bribes, 42.0\% did not know the official fees; brokers (\emph{dalals}) were involved in corruption reported by 39.4\% of passport users and 36.6\% of BRTA users~\cite{tib2024nhs}. In a study of land offices in Mymensingh, 18\% of respondents said e-mutation did not reduce their visits; the author names limited process awareness, missing documents and broker interference as probable reasons~\cite{begum2023emutation}. Another government survey found that 31.67\% of adults who dealt with a public official in the past 12 months paid a bribe, while only 51.28\% of civil-document applicants were satisfied with processing times~\cite{bbs2025cps}. Charters provide these official facts, and 98.9\% of households own a mobile phone~\cite{bbs2026ict}. Answering from charters cannot eliminate corruption or delays, but can address information gaps around official fees, documents and procedures.

Yet access to official information does not guarantee that citizens can retrieve it easily. Citizens ask questions in casual or regional Bangla, romanized Bangla, or English. Although language models understand these styles, they often state facts no source supports~\cite{ji2023hallucination}. On our test sets, four LLMs answering from memory are right for at most 3.2\% of questions. In a small probe of the ChatGPT, Claude, Grok and Qwen apps, none of 18 answers fully matched the charter and five contradicted it (Appendix~\ref{app:chatbots}). Retrieval-augmented generation (RAG;~\citealp{lewis2020rag}) also falls short, reaching at most 61.8\%, 58.4\% when given the correct charter text and 62.6\% when given the correct record (Figure~\ref{fig:teaser}; Section~\ref{sec:eval}).

We present \sys{}, a live system designed to close this gap, and \fw{} (route, then fill), the method behind it. \fw{} stores each charter fact as a field of a service record with a link to its source cell, matches the question to one record, and fills the answer from the record's fields. Matching a question to a known list of services is a form of intent classification; what \fw{} adds is how the match is used. Answers contain only charter facts, each fact links to its exact source, and charter updates become small reviewed edits.

\vspace{3mm}
\textbf{Our core contributions are:}
\begin{enumerate}[
    leftmargin=1.2em,
    itemsep=0.3pt,
    topsep=0.3pt,
    parsep=0pt,
    partopsep=0pt
]

\item \fw{}, a framework that formulates citizen charter QA as routing each
question to a specific service record and extracting answers directly from
its structured fields (Section~\ref{sec:system}).

\item \sys{}, a deployed bilingual chatbot and office console, alongside
\data{}, a public corpus of Bangladeshi citizen charters in both textual
and structured formats (Sections~\ref{sec:setup} and~\ref{sec:demo}).

\item A systematic evaluation on held-out generated and human-written
questions, demonstrating that \fw{} outperforms RAG and standard retrieval
baselines, supported by a comprehensive ranker ablation
(Section~\ref{sec:eval}).

\item A user study and survey involving 56 citizens, evaluating \sys{}
against ChatGPT and Google in terms of answer quality and practical
usefulness (Section~\ref{sec:eval}).

\end{enumerate}

\insummary{Bangladeshi citizens need exact fees, documents and processing times before
they visit an office, and these facts sit in charters spread across more than a thousand office
websites. Chatbots answering from memory almost never get them right, and even the best RAG setup
gets close to four in ten wrong. \sys{} matches each question to one service record and copies the
answer from the charter cell it came from.}

\section{The \sys{} System}
\label{sec:system}

\begin{figure*}[t]
\centering
\includegraphics[width=\textwidth]{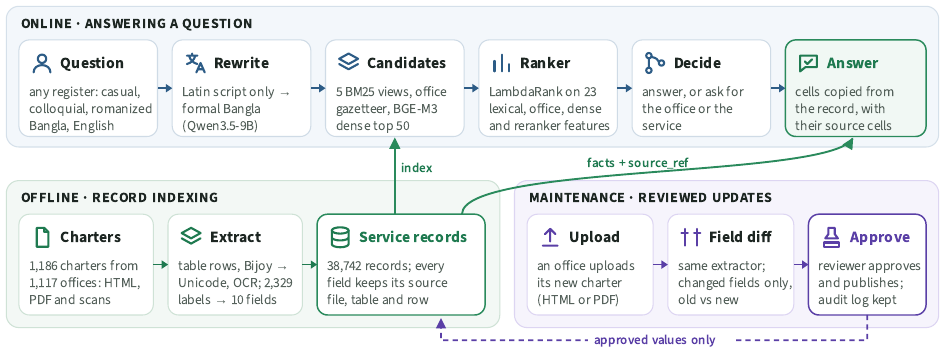}
\caption{\textbf{\fw{} in \sys{}.} Offline, charter rows become records whose fields
keep their source. Online, a question is matched to one record and answered
from its fields. In maintenance, changes from an uploaded charter reach the
records only after a reviewer approves them.}
\label{fig:arch}
\end{figure*}

\sys{} has a chat for citizens and a console for office staff, both over one
store of service records that \fw{} builds and uses in three stages
(Figure~\ref{fig:arch}).

\noindent \parhead{Offline: Record Indexing.}
Each record is one row of one charter table at one office. PDFs in the old
Bijoy font encoding are converted to Unicode with fixed rules and scans are
transcribed with OCR. The 2,329 different column names map to ten standard
fields, such as fee, processing time and required documents. Each record keeps
its file, table and row (\texttt{source\_ref}), and records with the same
service name at different offices form one service (Appendix~\ref{app:indexing}).

\noindent \parhead{Online: Question Answering.}
Questions written mostly in Latin letters are rewritten into formal Bangla by
Qwen3.5-9B~\cite{qwen35}; the ranker sees both forms, so a poor rewrite does
not decide the result alone. Five BM25 indexes~\cite{robertson2009bm25} over
names, romanized names and full text, the records of the best-matching
offices, and the 50 nearest records by BGE-M3~\cite{chen-etal-2024-m3} form
the candidates; they contain the correct record for 100\% of name-given and
87.4\% of name-free test questions. A LambdaRank
model~\cite{burges2010lambdamart,ke2017lightgbm} ranks them with 23 features,
including bge-reranker-v2-m3~\cite{li2023making,chen-etal-2024-m3} scores. \fw{} asks for the
office only when the top results are one service at several offices and the
question names none, and asks which service is meant when two differ by less
than a margin set on dev. The answer copies the requested cells of the chosen
record; a plain-language version is shown only if a number check finds all its
numbers in the record (Appendix~\ref{app:matching}). The evaluated system never
abstains, since every test question is answerable; the live portal declines
off-topic questions with a scope check (Appendix~\ref{app:live}).

\noindent \parhead{Maintenance: Reviewed Updates.}
An officer uploads a new charter version. \fw{} reads it with the same
extractor and compares the standard fields with the stored records, so only
real value changes are listed. Approved and published changes reach the live
answer, which then cites the uploaded charter; pending or rejected ones never
do, and an audit log records every step.

\subsection{Deployed Portal}
Ranking all 33,564 deduplicated current records at once makes a described
situation compete with near-identical rows from hundreds of offices. When the ranker is unsure (it would decline or ask, or its answer came from a fallback),
the portal therefore first maps the question with one LLM call to one of 25
everyday services, each with a plain description, or to none. It then works
only inside that service's rows: the office the citizen names or types, a
mapped area (e.g., the Dhaka WASA zones of Mirpur), or otherwise the likely
offices, from which the citizen picks before any fact is shown. On dev, answers
reached through a fallback were wrong for 70\% of the questions that reached
it, against 6\% on the direct path, so the portal shows those as options
(Appendix~\ref{app:live}).

\subsection{Implementation}
\sys{} is a Flask application in a Docker container on a one-vCPU server,
with a CDN and rate limits; it needs no GPU. Qwen3.5-9B,
Qwen3.5-35B-A3B and BGE-M3 are called through hosted APIs, while the index, the
ranker and answer filling run on the CPU. The live ranker is trained on both
dev sets and omits the cross-encoder, which no hosted API serves; we report
this \emph{deployed} configuration and the \emph{full} one with it (GPU). On the human set, a question takes
4.6\,s at the median and 12.5\,s at the 95th percentile, including a follow-up
turn when the portal asks back. If a model
call fails, the lexical ranker takes over and the trace says so. Questions are
logged as typed, without IP addresses, with answer feedback; reviewer
decisions go to append-only logs.

\section{Experimental Setup}
\label{sec:setup}
\label{sec:data}

\begin{table}[t]
\caption{\textbf{\data{} at a glance.} CC BY 4.0.}
\label{tab:data}
\centering
\resizebox{\linewidth}{!}{
\begin{tabular}{@{}lr@{}}
\toprule
\rowcolor{hdr}Statistic & Count \\
\midrule
Offices / charters & 1,117 / 1,186 \\
Records / services & 38,742 / 7,748 \\
Raw labels $\rightarrow$ fields & 2,329 $\rightarrow$ 10 \\
Real versions of one charter & 10 \\
\midrule
Name-given questions (dev / test) & 1,311 / 500 \\
Name-free questions (dev / test) & 358 / 485 \\
Name-free, training only & 401 \\
\bottomrule
\end{tabular}}
\end{table}

\subsection{Data} We collected 1,186 charters from 1,117 offices (HTML, PDF
and scans) and built \data{} (Table~\ref{tab:data}). \emph{Name-given}
questions mention the service; \emph{name-free} questions avoid its official
name and describe the need; about half still mention the service in some form, so we also report
the strictly name-free half. Both were generated from the records by Claude
models, name-given questions in casual, colloquial and romanized Bangla and
name-free ones also in English, and every test question was
human-reviewed. Dev and
test share no records, and the test files were sealed before any test run
(Appendix~\ref{app:data}). We also collected 50 held-out questions written by
10 volunteers following a written guide: writers chose one of 22 covered
services and wrote in their own words, half naming the service and half
describing only the situation (26 Bangla, 12 romanized, 12 English). All 22
services are among the 25 the router knows, and the
four sources added to the portal (Appendix~\ref{app:live}) predate the
questions, which were sealed before any run.

\subsection{Protocol and metrics} We tune the full configuration on dev data
and run it once on test. The generated sets also informed development of the
live portal; we report its answer accuracy only on the independent human-written
set, which informed no design choice. Answers are scored in three ways. \emph{Correct}: the
answer contains the reference answer. \emph{Unsupported}: it states a number that is neither in
the text the model was given nor in the question. \emph{Abstained}: the system
declined to answer. On the human-written set, most questions name no office, so
an answer is correct when it contains the asked fact as stated in any charter
row of the gold service; this rule is the same for all systems and favors the
baselines, which may state any office's value. For finding the right record, \emph{R@$k$} (also hit@$k$)
is how often it is among the top $k$ results, and \emph{MRR} is the average of
one over its rank. We give 95\% bootstrap confidence
intervals~\cite{koehn-2004-statistical} (Wilson intervals on the human set) and
paired exact tests for differences between systems. Facts are scored by string matching,
never by an LLM judge (Appendix~\ref{app:runs}). When \sys{} asks back, a
simulated user picks the gold option if it is listed and otherwise types the
gold office; \sys{} asks at most once, for 4.2\% of name-given and 52.4\% of
name-free test questions. RAG gets no such turn, so we first compare without
asking back.

\subsection{Baselines} The RAG baselines use four generators: three small
open-weight models that an office could host itself (Qwen3.5-9B,
Gemma-3-12B~\cite{gemma3} and Llama-3.1-8B~\cite{llama3}) and the API model
GPT-6 Luna, all with greedy decoding (temperature 0), so each run gives the
same output. Passage and records RAG get the top three
records of \emph{our} ranker as text or as records; oracle RAG gets the
correct record's charter text.

\subsection{User survey} In an anonymous bilingual online form (9--11 December
2026), each participant copied five fixed questions, in Bangla, romanized Bangla and
English, into \sys{}, ChatGPT and Google. For five criteria (Q1
most exact facts, Q2 easiest to understand, Q3 shows the official source, Q4 most
trusted, Q5 use next time) they ticked any of the three or none, and rated six
statements about \sys{} from 1 to 5 (Appendix~\ref{app:survey}). We report Wilson
95\% intervals and exact McNemar tests.

\subsection{System Demonstration}
\label{sec:demo}

\begin{figure*}[t]
\centering
\includegraphics[width=\textwidth]{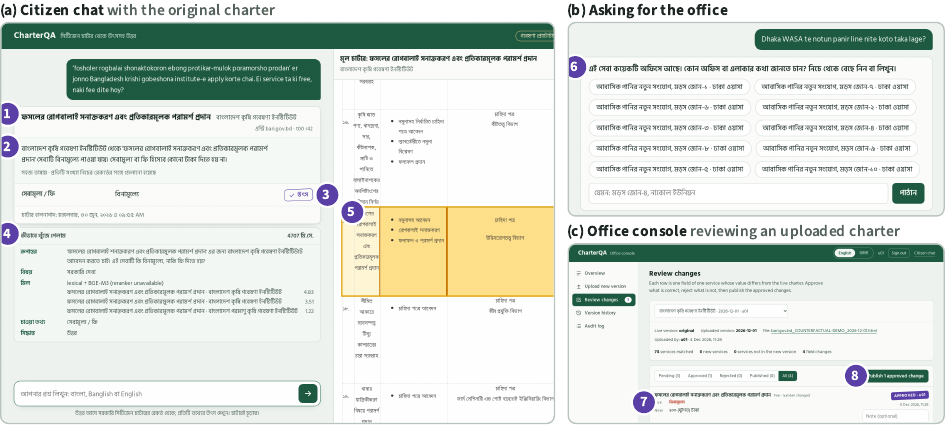}
\caption{\textbf{The live system.} (a) A romanized Bangla question answered as a
register entry \textcircled{\scriptsize 1} with a plain-language version that
passed the number check \textcircled{\scriptsize 2}; the source stamp
\textcircled{\scriptsize 3} opens the original charter with the row highlighted
\textcircled{\scriptsize 5}, and the trace \textcircled{\scriptsize 4} shows
each step. (b) The service exists in ten Dhaka WASA zones, so \sys{} asks which
one \textcircled{\scriptsize 6}. (c) An officer reviews an uploaded charter:
old values struck through, new values below \textcircled{\scriptsize 7}, then
approves and publishes \textcircled{\scriptsize 8}. The upload is an edited copy
of a real charter.}
\label{fig:demo}
\end{figure*}

\noindent \parhead{Citizen chat.} The chat opens in Bangla with an English switch
(Figure~\ref{fig:demo}a,b). Every fact has a source stamp, unclear offices or
services get options to tap, and other topics are declined.
\\
\noindent \parhead{Office console.} Staff sign in with personal accounts, upload a new
charter version, check the changed fields and publish the approved ones
(Figure~\ref{fig:demo}c); the live answer then cites the new charter. A
reviewer account opens a private sandbox with a demo file, so visitors can try
the full loop safely.

\section{Results and Discussion}
\label{sec:eval}

\subsection{Overall Performance}
\begin{table*}[t]
\caption{\textbf{Retrieval of the gold record on the test sets (\%).} Cor.: correct
answers filled from the system's top record, without asking back. All systems rank
the same record index; baselines use the Qwen3.5-9B rewrite for Latin-script
questions, our ranker both question forms. The cross-encoder and our ranker rank the
evaluated candidate pool. Only our ranker is trained (on dev); the others are off
the shelf, and RRF~\cite{cormack2009rrf} is unweighted ($k{=}60$). LLM picks: Qwen3.5-9B chooses one of our
ranker's top 10. Nothing is tuned on test.}
\label{tab:retrieval}
\centering\footnotesize
\renewcommand{\arraystretch}{0.92}
\setlength{\tabcolsep}{5pt}
\begin{tabular}{@{}lccccc|ccccc@{}}
\toprule
 \rowcolor{hdr}& \multicolumn{5}{c|}{Name-given (n = 500)} & \multicolumn{5}{c}{Name-free (n = 485)} \\
\rowcolor{hdr}Retriever & MRR & R@1 & R@5 & R@50 & Cor. & MRR & R@1 & R@5 & R@50 & Cor. \\
\midrule
BM25 (words, full record) & 81.5 & 76.0 & 88.0 & 94.8 & 75.0 & 14.6 & 10.1 & 18.1 & 42.9 & 11.3 \\
BM25 (char n-grams, office + name) & 94.2 & 92.4 & 96.0 & 98.4 & 90.6 & 26.3 & 17.3 & 34.6 & 59.6 & 21.6 \\
Dense (BGE-M3) & 92.7 & 89.0 & 97.4 & 98.8 & 88.4 & 55.1 & 45.8 & 66.2 & 83.5 & 51.5 \\
Hybrid (BM25 + dense, RRF) & 90.1 & 86.6 & 94.2 & 99.0 & 85.4 & 37.1 & 26.4 & 46.8 & 82.9 & 29.9 \\
Cross-encoder (our candidates) & 95.7 & 93.2 & 98.8 & 99.8 & 92.0 & 63.7 & 53.8 & 76.9 & 87.0 & 57.5 \\
\midrule
\rowcolor{hl}\sys{} ranker & 98.9 & 98.0 & 100.0 & 100.0 & 96.6 & 65.0 & 56.5 & 75.5 & 86.6 & 59.4 \\
LLM picks from ranker's top 10 & -- & 92.8 & -- & -- & 92.0 & -- & 51.1 & -- & -- & 54.6 \\
\midrule
Oracle record (upper bound) & -- & -- & -- & -- & 97.2 & -- & -- & -- & -- & 93.8 \\
\bottomrule
\end{tabular}

\end{table*}

\begin{table*}[t]
\caption{\textbf{Answer correctness (\%).} LLM rows use Qwen3.5-9B;
Table~\ref{tab:pergen} gives all four generators. Cor.: correct; on the generated set \sys{} must also use the
gold office, on the human set an answer may use any office's row of the gold service
(Section~\ref{sec:setup}). Uns.: a stated number found neither in the text the system
was given nor in the question. Abs.: abstained (a miss). Full: with the
cross-encoder; deployed: the live portal end to end (hosted APIs, no cross-encoder,
service-first routing). Oracle rows and the full configuration need gold records or
GPU features that the human set lacks.}
\label{tab:rag}
\centering\footnotesize
\renewcommand{\arraystretch}{0.92}
\setlength{\tabcolsep}{4.5pt}
\begin{tabular}{@{}lccc|ccc|cccc@{}}
\toprule
 \rowcolor{hdr}& \multicolumn{6}{c|}{Generated test set} & \multicolumn{4}{c}{Human-written held-out set (n = 50)} \\
 \rowcolor{hdr}& \multicolumn{3}{c|}{Name-given (n = 500)} & \multicolumn{3}{c|}{Name-free (n = 485)} & & Names & Situation & \\
 \rowcolor{hdr}& Cor.$\uparrow$ & Uns.$\downarrow$ & Abs. & Cor.$\uparrow$ & Uns.$\downarrow$ & Abs. & Cor.$\uparrow$ & service & only & Uns.$\downarrow$ \\
\midrule
Closed-book LLM & 1.2 & 48.6 & 2.8 & 2.5 & 66.2 & 3.9 & 16.0 & 16.0 & 16.0 & 24.0 \\
Passage RAG & 55.2 & 1.8 & 3.8 & 27.4 & 4.7 & 30.7 & 20.0 & 32.0 & 8.0 & 6.0 \\
Records RAG & 56.8 & 2.0 & 3.4 & 30.7 & 4.5 & 28.4 & 16.0 & 24.0 & 8.0 & 4.0 \\
Oracle document RAG & 58.4 & 2.2 & 3.4 & 42.1 & 5.8 & 25.1 & -- & -- & -- & -- \\
LLM given gold record & 62.6 & 2.4 & 3.2 & 46.4 & 3.7 & 23.7 & -- & -- & -- & -- \\
\midrule
\rowcolor{hl}\sys{}, full (GPU) & \textbf{96.6} & \textbf{0.0} & 0.0 & \textbf{68.7} & \textbf{0.0} & 0.0 & -- & -- & -- & -- \\
\rowcolor{hl}\sys{}, deployed (CPU) & -- & -- & -- & -- & -- & -- & \textbf{70.0} & \textbf{84.0} & \textbf{56.0} & \textbf{0.0} \\
\bottomrule
\end{tabular}

\end{table*}

\begin{figure*}[t]
\centering
\includegraphics{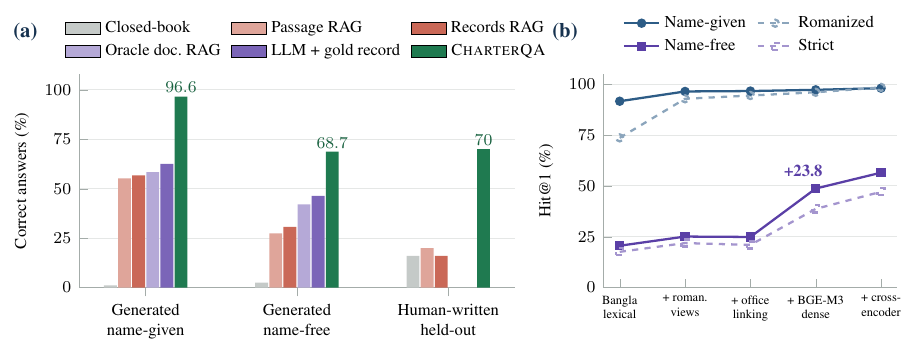}
\caption{\textbf{Results at a glance.} (a)~Correct answers (\%) from Table~\ref{tab:rag}; LLM rows use
Qwen3.5-9B, and \sys{} is the full configuration on the generated sets and the deployed one on the
human-written set. (b)~Hit@1 (\%) on test as ranker feature groups are added (Table~\ref{tab:ablation});
Romanized: romanized name-given questions; Strict: strictly name-free questions.}
\label{fig:glance}
\end{figure*}

\noindent \parhead{Records beat RAG.} Without asking back, \sys{} answers 96.6\% of
name-given and 59.4\% of name-free questions (Table~\ref{tab:retrieval}),
against at most 61.8\% and 31.1\% for RAG with retrieval and 58.4\% and 42.1\%
for RAG given the correct charter, over four generators
(Table~\ref{tab:pergen}); clarification raises name-free to 68.7\%. Given the
correct record, an LLM still reaches only 62.6\% and 46.4\%, against 97.2\% and
93.8\% for filling from it. \sys{} states no unsupported number (RAG
1.8--5.8\%, closed-book 48.6--66.2\%). Scoring by string containment suits
copied cells and explains part of the gap: on fee and time questions, whose
answers are short, \sys{} is correct for 94.4\% and 62.6\% against 74.1\% and
45.3\% for RAG with retrieval; partial credit does not change the ranking
(Appendix~\ref{app:runs}).
\insummary[Summary]{Copying answers from records works far better than letting a model write
them. \sys{} answers 96.6\% of name-given and 68.7\% of name-free test questions correctly, while an
LLM handed the correct record reaches only 62.6\% and 46.4\%, and \sys{} never states an unsupported
number.}

\subsection{Deployment Performance}
\noindent \parhead{The deployed configuration.} On the 50
held-out questions written by volunteers, the deployed configuration answers
70\% correctly, against at most 30\% for RAG and 16\% closed-book with either
Qwen3.5-9B or GPT-6 Luna (Table~\ref{tab:rag}); the any-office rule credits
common values such as ``free of charge'', which helps closed-book here. It
answers 84\% of questions that name the service (95\% interval 62--90\%) and
56\% of those that only describe a situation (34--70\%); overall interval
56--81\%, and it is right on 23 questions where the best RAG row is wrong and
wrong on 3 where it is right (p $<$ 0.001). It states no unsupported number.
Without the four sources added after the freeze (Appendix~\ref{app:live}), it
answers 60\%; the baselines retrieve from the same index, added sources
included.

\begin{table*}[t]
\caption{\textbf{Ranker ablation on test (\%, before clarification).} Rom.: H@1 on
romanized questions; Strict: H@1 on strictly name-free questions.}
\label{tab:ablation}
\centering
\renewcommand{\arraystretch}{0.92}
\setlength{\tabcolsep}{3pt}
\begin{tabular*}{\textwidth}{@{\extracolsep{\fill}}lcccc|cccc@{}}
\toprule
\rowcolor{hdr}
& \multicolumn{4}{c|}{Name-given} & \multicolumn{4}{c}{Name-free} \\

\rowcolor{hdr}
Ranker features & H@1 & H@3 & MRR & Rom. & H@1 & H@3 & MRR & Strict \\

\midrule
Bangla lexical views & 91.6 & 94.8 & 93.5 & 73.6 & 20.6 & 34.0 & 30.6 & 17.6 \\
+ romanized views & 96.4 & 98.8 & 97.7 & 92.8 & 25.1 & 41.4 & 36.1 & 21.9 \\
+ office linking & 96.6 & 99.0 & 97.9 & 94.4 & 24.9 & 41.6 & 36.3 & 21.0 \\
+ BGE-M3 dense & 97.2 & 99.2 & 98.2 & 96.0 & 48.7 & 63.7 & 57.9 & 38.7 \\

\rowcolor{hl}
+ cross-encoder (full) & 98.0 & 99.8 & 98.9 & 98.4 & 56.5 & 72.0 & 65.0 & 47.1 \\

\midrule
\bottomrule
\end{tabular*}
\end{table*}

\noindent \parhead{Retrieval baselines.} In Table~\ref{tab:retrieval}, character BM25
over office and service names is strong when the service is named (R@1
92.4), and dense BGE-M3 is the best single retriever for name-free questions
(45.8). Fusing word BM25 with dense retrieval hurts on name-free questions
(26.4), where word overlap with the charter is weak. Filling from the cross-encoder's top record already gives 92.0\% and 57.5\%,
so most of the gain over RAG comes from answering from records. The learned
ranker beats the cross-encoder at R@1 on name-given questions (98.0 vs.\ 93.2,
p $<$ 0.001) but not significantly on name-free ones (56.5 vs.\ 53.8,
p = 0.13), and an LLM choosing among the ranker's own top 10 does worse than its
first choice (R@1 92.8 and 51.1).

\noindent \parhead{What the ranker needs.} Table~\ref{tab:ablation} adds the feature
groups one at a time and removes each from the full ranker. Romanized views
carry romanized Bangla (hit@1 73.6 $\rightarrow$ 92.8), and dense and
cross-encoder features carry name-free questions, where word overlap alone
reaches 20.6: BGE-M3 adds 23.8 points and the cross-encoder 7.8. The LLM rewrite
adds 1.6 points (2 of 125) on romanized questions.

\noindent \parhead{By writing style.} Accuracy of the full configuration is similar
across writing styles: 93.3--97.3\% for name-given and 66.7--76.9\% for
name-free questions; the hardest case is a name-free question that never
mentions the service (60.5\%).

\noindent \parhead{Change detection.} On typed edits to records (27 fees, 91 times,
132 added and 51 removed documents, 23 renamed officers), the field-level
comparison finds all 324 changes and none in 876 unchanged records (254 with
only digit-script or spacing edits).

\begin{figure*}[t]
\centering
\includegraphics[width=\textwidth]{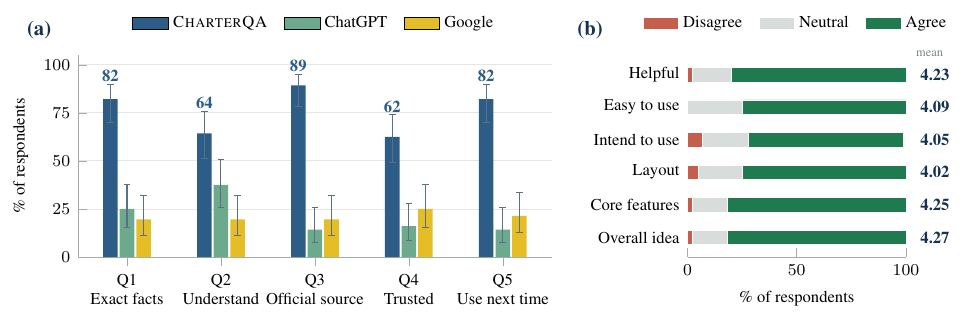}
\caption{\textbf{Survey of 56 citizens.} (a)~Share of respondents who ticked each
system for Q1--Q5 (questions in Table \ref{tab:pref}, full details in \href{https://github.com/ahmfuad/CharterQA/blob/main/docs/USER_SURVEY.md}{GitHub}; several could be ticked; error bars: 95\% Wilson intervals; blue
numbers: \sys{}'s share). (b)~Agreement with six statements about \sys{}; right: mean
on 1--5.}
\label{fig:survey}
\vspace{5mm}
\end{figure*}

\insummary[Summary]{On 50 volunteer-written questions, the deployed system answers 70\% correctly, more than twice the best RAG baseline (30\%). Most of the gain comes from retrieving the correct service record and extracting its fields directly, rather than generating answers from retrieved text.}

\subsection{User Study}
All 56 respondents gave informed consent. Of these, 43\% were aged
18--24, 54\% lived in Dhaka, and 57\% reported using chatbots almost
daily (Appendix Table~\ref{tab:profile}). We asked respondents to
compare \sys{} with ChatGPT and Google across five questions.
Respondents selected \sys{} most often for providing exact facts
(82\%, Q1), identifying official sources (89\%, Q3), trustworthiness
(62\%, Q4), and willingness to use it again (82\%, Q5). For each of
these questions, ChatGPT and Google received at most 25\% of the
selections (Figure~\ref{fig:survey}a). The difference was smaller for
ease of understanding (Q2), where 64\% selected \sys{} and 38\%
selected ChatGPT. All ten pairwise comparisons between the systems
were statistically significant (exact McNemar tests, uncorrected;
$p<0.001$, except $p=0.036$ for Q2 against ChatGPT). However, 20\%
of respondents trusted none of the three systems.

We also asked respondents to rate six statements about \sys{} on a
five-point scale. The mean ratings ranged from 4.02 to 4.27, with
71--82\% agreeing with each statement; the overall mean was 4.15
(Figure~\ref{fig:survey}b). Exploratory, uncorrected tests found
lower overall ratings among respondents living in Dhaka than among
those living elsewhere (3.98 vs.\ 4.35; $p=0.04$). Trust was also
lower among respondents who typed in English than among those who
typed in Bangla (43\% vs.\ 87\%; $p=0.014$). We found no significant
difference in ratings based on how frequently respondents used
chatbots.

Finally, two of the five written comments suggested using simpler wording, pointing to an area for improving the system's responses. Other comments appreciated having access to official information in one place.

\insummary[Summary]{In the survey of 56 citizens, \sys{} was preferred over ChatGPT and Google for factual accuracy, official sourcing, and future use, with 82\% willing to use it again.}

\section{Related Work}
\label{sec:related}
\noindent \parhead{Public-service assistants.} Chatbots between citizens and
government are studied in e-government~\cite{androutsopoulou2019chatbots} and
multilingual
administration~\cite{anastasiou-etal-2022-machine,anastasiou-2022-enrich4all},
and PubHealthBench~\cite{harris2025pubhealthbench} shows that LLMs know less
about government guidance when answering freely. hoBIT~\cite{yoonseo-etal-2026-hobit}
asks for missing profile details, as \sys{} asks for the office, and grounds
answers in source-linked evidence chunks. None copies each fact from one
table cell or has staff approve each field change.

\noindent \parhead{Grounding, intent detection and ranking.} RAG and citation
generation~\cite{lewis2020rag,karpukhin-etal-2020-dense,gao-etal-2023-enabling}
link text to passages, and later work measures support
post hoc~\cite{rashkin-etal-2023-measuring,min-etal-2023-factscore}; in \fw{}
each fact comes from a record field. FAQ retrieval also returns stored
answers~\cite{sakata2019faq}. Routing is intent detection~\cite{casanueva-etal-2020-efficient} with
out-of-scope questions~\cite{larson-etal-2019-evaluation},
which we solve with learning to rank over lexical, dense and cross-encoder
signals~\cite{nogueira2019passage}, plus clarifying
questions~\cite{aliannejadi2019clarifying} and selective
answering~\cite{geifman2017selective,kamath-etal-2020-selective}. Romanized Bangla~\cite{fahim-etal-2024-banglatlit} and code-mixed
text~\cite{khanuja-etal-2020-gluecos} are hard, Bangla has few NLP
resources~\cite{bhattacharjee-etal-2022-banglabert,bhattacharjee-etal-2023-banglanlg,ekram-etal-2022-banglarqa},
and facts change over time~\cite{zhang-choi-2021-situatedqa,kasai2023realtimeqa}. Table QA parses
tables~\cite{herzig-etal-2020-tapas} or tables and
text~\cite{chen-etal-2020-hybridqa,chen2021ottqa}; \fw{} instead normalizes
noisy tables from many offices into records once and copies cells at answer
time, so each answer stays traceable and updatable.

\insummary{Earlier government chatbots and grounded QA systems link answers to passages
or check support after the answer is written. \sys{} instead copies each fact from a single table
cell and has staff approve every field change. Matching a question to a service is intent
detection, which we handle with learning to rank.}

\section{Conclusion}
\sys and \fw answer citizen questions from charter cells, with reviewed updates, and consistently outperform RAG baselines; 82\% of 56 surveyed citizens said they would use \sys again. The system runs without a GPU and supports Bangla, romanized Bangla and English across 38,742 records from 1,186 government charters. In the user study, 89\% preferred \sys for official sourcing and 82\% for factual accuracy, with significantly higher preferences than ChatGPT and Google across all evaluated questions. The results show that record based retrieval can provide more reliable answers to public service questions while keeping each answer traceable to its official source.

\section*{Acknowledgements}
Claude (Anthropic) assisted with coding, paper editing and question generation (both name-given and name-free). We verified everything and take full responsibility.

\section*{Ethics Statement}
\sys{} helps citizens find information; the official charter remains the
binding source, and every answer shows its source and charter date. The citizen
chat needs no login and stores no profile. Questions are sent to hosted model
APIs, and questions and answer feedback are logged without IP addresses, as the
page states. The 10 question writers were recruited selectively, took part
voluntarily without payment and gave consent; their questions describe imagined
situations and contain no personal data. The 56 survey respondents took part
anonymously and voluntarily and consented on the form; no name, email or phone
number was collected, and responses are reported only in aggregate. Officer
names and contact details appear because offices publish them for citizens; we
add no personal data.

\section*{Broader Impact}
The surveys cited in Section~\ref{sec:intro} tie bribes, broker use and repeated
visits partly to citizens not knowing the official fee, documents and process.
\sys{} gives these facts, with their source, for free, in the citizen's own
writing style and on a phone, so we expect it to help most those who now depend
on intermediaries. We have not measured effects on what citizens pay, how often
they visit offices or how long services take; that needs a field study.
Wrong or outdated records would mislead, so the safeguards (source links, staff
approval of field changes) depend on accurate extraction, timely charter
publication and institutional oversight. We have not evaluated extraction
accuracy or updating from newly published charters, and the office console is a
proposed workflow. \sys{} improves access to published information and does not
replace accountable institutions.
The deployment covers 25 services. Most test questions are generated; the
human-written set has 50. The deployed configuration is less accurate than the
full one. The survey is a convenience sample of 56 mostly young, urban
respondents who knew which system was which, with \sys{} listed first; it
measures perceived quality, not behavior or answer correctness.

\section*{Licenses, Data and Reproducibility}
\data{} is released under CC BY~4.0: the charter texts, which government offices
publish for citizens (with the source URL of each charter; we do not
redistribute the original files), and our records, questions and annotations.
The \sys{} code and trained models are released under Apache-2.0
(\url{https://github.com/ahmfuad/CharterQA}). \sys{} uses Qwen3.5-9B and
Qwen3.5-35B-A3B (Apache-2.0), BGE-M3 (MIT), bge-reranker-v2-m3 (Apache-2.0),
LightGBM (MIT) and the bijoy2unicode converter (MIT). Gemma-3-12B, Llama-3.1-8B
and GPT-6 Luna serve only as baselines, under their providers' terms. The
\href{https://huggingface.co/datasets/ahmfuad01/CharterBase}{\data{} release}
contains the charter texts, the records and all question sets, and links to the
\href{https://charterqa.factorite.com}{live system}.

\bibliography{references}

\clearpage
\appendix
\colorlet{seccol}{cqpurple}

\setlength{\parskip}{0pt}
\setcounter{dbltopnumber}{4}\renewcommand{\dbltopfraction}{0.9}
\begin{table*}[t]
\caption{\textbf{Test questions on which \sys{} and GPT-6 Luna differ.} \sys{} gives the charter value with its source cell;
GPT-6 Luna (API, closed-book) gives a different one. Chosen from 34 such
fee or time questions. Closed-book, GPT-6 Luna is correct for 3.2\% of
name-given and 1.7\% of name-free test questions.}
\label{tab:luna}
\resizebox{\linewidth}{!}{
\begin{tabular}{p{13cm}p{7cm}p{3cm}}
\toprule
\rowcolor{hdr}Question (translated; register) & GPT-6 Luna, closed-book (abridged) & Charter value \\
\midrule
How long does it take to get technical advice on silk production for private organisations or NGOs from the Bangladesh Silk Development Board? (casual) &
``According to the Board's published citizen charter, usually 7 working days'' & 03 working days \\
Within what time should BSCIC register new or existing cottage, micro, small, medium and large industries? (romanized) &
``The prescribed time for this registration is 10 working days'' & 3 working days \\
Within what time should the Bangladesh Agricultural Research Institute provide research support to postgraduate and PhD students? (colloquial) &
``According to BARI's citizen charter, within 30 working days of the application'' & 1 to 12 months \\
What is the fee per year for registering a birth or death more than two years after the date, at Sujanagar Upazila? (casual) &
``BDT 50 for each year'' & BDT 5.00 per year \\
After applying at the Raipur Union land office, how long does mutation or notice issuance usually take? (casual, name-free) &
``Usually 28 working days'' & At most 45 days \\
\bottomrule
\end{tabular}
}
\end{table*}

\begin{table*}[!t]
\centering\scriptsize
\renewcommand{\arraystretch}{0.92}
\begin{minipage}[t]{0.53\textwidth}
\captionof{table}{\textbf{Respondents ticking each system.} Of 56; in brackets, ticked
alone. $p$: exact McNemar test of \sys{} against ChatGPT or Google Search (with default AI overview) in user device.}
\label{tab:pref}
\setlength{\tabcolsep}{1.8pt}
\begin{tabular}{@{}lcccccc@{}}
\toprule
\rowcolor{hdr}Criterion & \sys{} & ChatGPT & Google & None & $p$ (GPT) & $p$ (G.) \\
\midrule
\rowcolor{hl}Q1. Exact facts & 46 (35) & 14 (5) & 11 (2) & 2 & $<$.001 & $<$.001 \\
Q2. Easiest to understand & 36 (27) & 21 (14) & 11 (5) & 0 & .036 & $<$.001 \\
\rowcolor{hl}Q3. Shows official source & 50 (40) & 8 (2) & 11 (4) & 0 & $<$.001 & $<$.001 \\
Q4. Most trusted & 35 (23) & 9 (4) & 14 (5) & 11 & $<$.001 & $<$.001 \\
\rowcolor{hl}Q5. Use next time & 46 (36) & 8 (3) & 12 (4) & 2 & $<$.001 & $<$.001 \\
\bottomrule
\end{tabular}
\end{minipage}\hfill
\begin{minipage}[t]{0.45\textwidth}
\captionof{table}{\textbf{Ratings of \sys{} (1--5).} Agree: 4--5, neutral: 3, disagree: 1--2 (\%).}
\label{tab:likert}
\setlength{\tabcolsep}{2pt}
\begin{tabular}{@{}lcccccc@{}}
\toprule
\rowcolor{hdr}Statement & Mean & SD & 95\% CI & Agree & Neutral & Disagree \\
\midrule
Helpful & 4.23 & 0.87 & 4.00--4.47 & 80 & 18 & 2 \\
Easy to use & 4.09 & 0.77 & 3.88--4.30 & 75 & 25 & 0 \\
Intend to use & 4.05 & 1.02 & 3.78--4.33 & 71 & 21 & 7 \\
Layout & 4.02 & 0.92 & 3.77--4.27 & 75 & 20 & 5 \\
Core features & 4.25 & 0.79 & 4.04--4.46 & 82 & 16 & 2 \\
Overall idea & 4.27 & 0.86 & 4.04--4.50 & 82 & 16 & 2 \\
\rowcolor{hl}\textbf{Mean of six items} & \textbf{4.15} & 0.62 & 3.98--4.32 & -- & -- & -- \\
\bottomrule
\end{tabular}
\end{minipage}
\end{table*}

\begin{table*}[!t]
\caption{\textbf{Respondent profile and results by group.} $n$ (\%): respondents; Rating: mean of six statements (1--5); Next: \% selecting \sys{} for future use.}
\label{tab:profile}
\centering\scriptsize
\setlength{\tabcolsep}{3pt}
\renewcommand{\arraystretch}{0.95}
\begin{tabular}{@{}lcccc@{\hspace{14pt}}lcccc@{\hspace{14pt}}lcccc@{}}
\toprule
\rowcolor{hdr}
Group & $n$ & \% & Rating & Next &
Group & $n$ & \% & Rating & Next &
Group & $n$ & \% & Rating & Next \\
\midrule
\multicolumn{5}{@{}l}{\textit{\textbf{Age}}} &
\multicolumn{5}{@{}l}{\textit{\textbf{Residence}}} &
\multicolumn{5}{@{}l}{\textit{\textbf{Chatbot use}}} \\
18--24 & 24 & 43 & 3.97 & 75 &
Dhaka city & 30 & 54 & 3.98 & 70 &
Almost daily & 32 & 57 & 4.08 & 81 \\
25--34 & 9 & 16 & 4.24 & 89 &
Other city/town & 17 & 30 & 4.27 & 100 &
Few times/week & 5 & 9 & 4.33 & 80 \\
35--44 & 10 & 18 & 4.45 & 90 &
Upazila/village & 8 & 14 & 4.56 & 88 &
Sometimes & 13 & 23 & 4.26 & 85 \\
45--59 & 10 & 18 & 4.35 & 90 &
Outside Bangladesh & 1 & 2 & 4.00 & 100 &
Never & 6 & 11 & 4.17 & 83 \\
60+ & 3 & 5 & 3.72 & 67 &
\multicolumn{5}{@{}l}{} &
\multicolumn{5}{@{}l}{} \\
\bottomrule
\end{tabular}
\end{table*}

\section{Data Preparation}
\label{app:data}
\label{app:indexing}
\noindent \parhead{Charter processing.} Legacy Bijoy PDFs were converted to Unicode using fixed mappings, and scanned pages transcribed with OCR. Each table row becomes a record; ``same as above'' cells inherit the preceding value. Headers, rows without service names and prose rows are excluded. The 2,329 column names map to ten fields. Duplicate records are merged, yielding 7,748 services, with office as a slot. Dhaka WASA has ten quarterly charter versions (March 2023 to June 2025), forming nine version pairs.
\\
\noindent \parhead{Question construction.} Name-given questions were generated by Claude models from records, and name-free questions by Claude models from scenarios. Reviewers retained only valid, answerable questions. Name-free questions mentioning a service form a separate subset. Test sets contain 300 casual, 75 colloquial and 125 romanized name-given questions, and 78 casual, 109 colloquial, 13 romanized and 285 English name-free questions. Ten volunteers wrote held-out questions without AI or charter access, following a guide covering 22 services. One annotator assigned gold services and requested facts, with references drawn from all charter rows for each service.

\section{Matching, Answering and Evaluation}
\label{app:matching}
\label{app:runs}
\noindent \parhead{Question rewriting.} Qwen3.5-9B (4-bit, greedy, no thinking) rewrites casual and romanized questions into formal Bangla using two examples. Bangla-script questions remain unchanged: rewriting fixed/broke 64.6\%/0.6\% of romanized routings and 2.3\%/5.4\% of casual Bangla routings.
\\
\noindent \parhead{Retrieval and ranking.} Four character n-gram BM25 indexes (office and service names, including romanized forms) and one word-level record index retrieve 30 candidates each. We add records from the top three offices and 50 BGE-M3 nearest records. LightGBM LambdaRank (300 rounds, 15 leaves) ranks candidates using 23 features, including retrieval scores, office matches, BGE-M3 and bge-reranker-v2-m3 scores. Embedding and reranking features use an NVIDIA T4 GPU.
\\
\noindent \parhead{Answering.} A dev-tuned margin of 1.0 triggers service clarification. Multilingual keyword rules identify requested fields, and a LightGBM reader selects matching cells or an overview. Prose charters return a short sentence window. Plain-language answers are shown only when all their numbers occur in the source record; copied cells remain visible.
\\
\noindent \parhead{Baselines and metrics.} We evaluate Qwen3.5-9B, Gemma-3-12B-it, Llama-3.1-8B-Instruct and GPT-6 Luna through hosted APIs (December 2026), with temperature 0 and a 200-token limit. We compare closed-book and source-only RAG. Passage RAG receives the top-three charter texts, records RAG their structured fields, and oracle RAG the gold record. Baselines use the deployed portal's top-three records because the frozen ranker requires unavailable GPU features.
\\
An answer is correct if \sys{} contains the normalized reference fact from the gold office, or a RAG answer contains that fact. Partial credit (at least 80\% of reference words) does not change the ranking: \sys{} achieves 96.8\% and 69.3\%, versus at most 71.0\% and 64.3\% for generators. Abstention is detected through phrases such as ``not found'' and ``do not know''. Median answer length is 107 characters for \sys{} and 46 for RAG. Confidence intervals are $\pm$0.9--4.6 points for RAG and $\pm$1.1--4.5 for retrieval R@1 (Table~\ref{tab:retrieval}).

\section{Live Deployment}
\label{app:live}
\label{app:models}

The live ranker is trained on both dev sets without cross-encoder features (hit@1: 0.906 name-given, 0.367 name-free). Live additions include scope checking (declines all 16 off-topic probes), abbreviation expansion, service-question consistency checks, Qwen3.5-35B-A3B fallback selection, aliases for 18 services and place routing for five cities and Dhaka WASA zones. Four sources were added after the freeze: the Election Commission charter (42 transcribed rows, 4 Dec. 2026), Rajshahi Development Authority, Dhaka North City Corporation and a sub-registry office (5 Dec.), selected using a separate 50-question development set. Service-first routing covers 25 services.
\\
On dev, fallback answers were wrong in 70\% of cases (142/202), and near-tied answers in 85\%, versus 6\% (80/1,341) on the direct path. These are shown as options rather than facts. Routing is used only when uncertain, since the limited service list may misroute rare services.

\begin{table}[h]
\caption{\textbf{Correct answers (\%) per generator.} Qw: Qwen3.5-9B, Ge: Gemma-3-12B, Ll: Llama-3.1-8B,
Lu: GPT-6 Luna. Strict: strictly name-free questions (n = 238), best generator.
\sys{}: without / with asking back.}
\label{tab:pergen}
\centering\scriptsize
\setlength{\tabcolsep}{1.6pt}
\begin{tabular}{@{}lcccc|cccc|c@{}}
\toprule
 \rowcolor{hdr}& \multicolumn{4}{c|}{Name-given} & \multicolumn{4}{c|}{Name-free} & Strict \\
\rowcolor{hdr} & Qw & Ge & Ll & Lu & Qw & Ge & Ll & Lu & best \\
\midrule
Closed-book & 1.2 & 2.0 & 1.2 & 3.2 & 2.5 & 2.1 & 1.0 & 1.7 & 1.3 \\
Passage RAG & 55.2 & 54.6 & 30.2 & 54.4 & 27.4 & 31.1 & 11.3 & 26.8 & 24.4 \\
Records RAG & 56.8 & 61.8 & 34.4 & 59.0 & 30.7 & 30.9 & 12.6 & 28.4 & 25.2 \\
Oracle doc.\ RAG & 58.4 & 54.0 & 38.2 & 55.0 & 42.1 & 39.4 & 25.4 & 39.2 & 40.3 \\
Gold record & 62.6 & 61.2 & 40.2 & 59.0 & 46.4 & 45.6 & 25.6 & 43.3 & 47.1 \\
\midrule
\rowcolor{hl}\sys{} & \multicolumn{4}{c|}{96.6} & \multicolumn{4}{c|}{59.4 / 68.7} & 49.6 / 60.5 \\
\bottomrule
\end{tabular}

\end{table}

\section{Errors of General-Purpose Chatbots}
\label{app:chatbots}
In November 2026, we tested ChatGPT, Claude, Grok and Qwen using default web settings on 20 name-free questions. Of 18 usable answers, none fully matched the charter: five were partly correct, five contradicted it, one gave a vague range and seven declined. For example, one quoted a mining-lease fee of BDT 5,000--10,000 against the charter's BDT 200,000. This was a small probe, not a controlled comparison. Table~\ref{tab:luna} gives five examples where closed-book GPT-6 Luna returned values differing from the charter, twice attributing them to it.

\section{User Survey}
\label{app:survey}
\noindent \parhead{Form.} A bilingual online survey (\href{https://github.com/ahmfuad/CharterQA/blob/main/docs/USER_SURVEY.md}{form}) collected responses on 1--11 December 2026. All 56 respondents consented. The anonymous form collected demographic, service-use, chatbot-use and language preferences, followed by five questions submitted verbatim to \sys{}, ChatGPT (new chat each) and Google. Respondents selected preferred systems (multiple choices allowed) and rated six statements on a five-point scale, with optional comments. The five questions covered Rajshahi building-plan fees and processing time, birth-registration correction time, Dhaka WASA connection costs and NID birth-year correction fees. They were written in different styles too.

\noindent \parhead{Analysis.} We report 95\% Wilson intervals for proportions and $t$ intervals for means. Exact two-sided McNemar tests were uncorrected; with Bonferroni correction ($\alpha=0.005$), all ten comparisons remained significant except ease of understanding against ChatGPT. All six ratings exceeded neutral (Wilcoxon signed-rank, $p<0.001$); their mean was 4.15 (SD 0.62), with Cronbach's $\alpha=0.81$. Excluding 11 respondents who gave identical ratings across all statements left 45 respondents and a mean of 4.12; 87\% still selected \sys{} for future use. Subgroup analyses used Kruskal--Wallis or Mann--Whitney tests for ratings and Fisher's exact test for trust; these were exploratory given small groups. Five comments requested simpler wording (two), praised Bangla answers (one), reported an initial NID-fee failure while praising official sources (one), and recommended independent verification (one).

\end{document}